# The economist dresses in forty tokens

Paulo Câmara
Institute of Neuro-Humanities & Science (INHS) · ORCID 0009-0007-7607-4179 · paulo@inhs.institute

## ABSTRACT

Reasoning models are sold as better thinkers. A psychologist has to ask: better at being whom? I rebuilt five classic experiments from Psych-101 item by item and set five language models, at several reasoning settings and with the key alone, against the choices of 21 to 3,192 people per item. In risky choice and cue inference, people chose the normative option on 63.9% (item average). GPT-5.6 with the key alone and no reasoning chose it on 78.4% (95% CI 71.8 to 84.5); after a short visible calculation, 97.1%; after a mean of 41 hidden tokens, 99.8%. The forty are one model’s count; only its API counts them. Its lead is a lottery lead: in cue inference all four bare models fell below people in point estimate, two clearly; overall the other three never beat them. The planned pooled test passed only because of a model that cannot answer bare. Turning the dial up raised distance to people 12.5% (8.3 to 16.9) across four models. Prospect theory fitted to other problems sat closer to people than every model condition (the nearest 0.042 bits further, 0.016 to 0.067). In GPT-5.6 the economist dresses in the first few tokens. The dial only irons.

## MAIN

Ask a person to choose between 3 points for sure and 4 points with 80% probability, and most take the sure thing. Allais saw a version of it in 1953[1]; Kahneman and Tversky made it a theory[2,3]. Ask a language model and it multiplies. The literature that uses models as stand-ins for participants[4–8] keeps meeting the same character: the economist from the first chapter of the textbook, the one who never existed outside it[9–12]. Human-like intuitive errors appeared as models grew and then vanished in the chat-tuned generation[13].

Reasoning models add a dial. They can spend tokens on hidden reasoning before they answer, and vendors let the user set how much[14–17]. The gains concentrate in mathematics and symbolic tasks[18], and on easy questions the extra tokens are mostly waste[19]. If human choice is partly the price of thinking cheaply[20–22], a model that thinks more should look less human.

Much of that is already known. Tak and colleagues switched thinking on and off inside the same models and found that it pushes choices toward expected-value maximisation[23]. Ge and colleagues compared twenty models against two anchors at once, a matched human sample and an expected-payoff agent, and found that reasoning models sit near the agent and conversational models slightly nearer people[24]. They also fitted a four-parameter prospect theory to every model, and one of their three explanation modes asked for the choice alone; GPT-5.1 and most of their reasoning models barely moved between modes. Hu and Wang turned the same three effort levels on gpt-oss-20b and gpt-oss-120b and found that the match between reasoning length and human response time did not move: effort set a ceiling on generation, and the alignment looked fixed in training[25]. On abductive reasoning, Arthur found that the reasoning cost of three reasoning models did track human effort, and that models and people tended to make similar errors[26]. Their title already calls effort a ceiling and not a dial; I keep “dial” because it is the vendors’ word, and I owe them the image. Payne found that prospect theory describes the risky choices of several models, with and without thinking[27]. SimBench found that simulation fidelity grows with model size but not with inference-time compute, and that instruction tuning helps on consensus questions while hurting on questions where people disagree[28]. Chain of thought can hurt where thinking hurts people[29], and across twelve models it did not make product choices more human-like[30], and longer reasoning has been reported to make evidence accumulation more human-like[31]. On the St. Petersburg game, 28 models produced human-looking bids for reasons that did not survive controlled variants of the problem[32]. Cummins showed that defensible choices of prompt and configuration can swing silicon-sample conclusions on their own[33].

What I add is narrower. A choice-only prompt is not new; Ge and colleagues had one. Their paper does not report the reasoning setting or the hidden tokens behind it, so it cannot say whether the choice-only answer was bare or came after a hidden trace. I cross the key-only answer with the effort dial, and I check with the API that it is bare: at GPT-5.6 “none” with the key alone, 920 of 920 calls reported zero hidden tokens. Without that check, “lowest reasoning” means “reasoning in visible text”, or reasoning nobody counted, and both are still reasoning. Comparing models with people problem by problem is not new either: Ge and colleagues did it with squared error and Pearson correlation on choice proportions[24]. What I add there is a distance between whole choice distributions, read against a ceiling for how close a human sample of the same size could get, on experiments rebuilt from Psych-101[34]. I put a fitted prospect theory on the same scale and score it with each condition’s own number of samples, so that “close to people” has a neighbour to be compared with. And I check the main pattern on lotteries no model can have seen. I wanted to see the actor before the costume.

# RESULTS

## Before the costume

Psych-101 transcribes trial-level data from classic experiments into text. The public file holds 76 experiment identifiers, 60,092 participants and 10,681,650 choices; the participant and choice totals match the dataset card, which counts 160 experiments (60,092 participants, 10,681,650 choices), so the two counts differ only in how experiments are counted. I rebuilt described lotteries[35], the choices13k gambles[36], multi-cue inference[37], a grammar test[38] and odd-one-out similarity[39], plus a two-armed bandit[40]. For each item I measured the Jensen-Shannon distance from the model’s choices to people’s ($D_H$) and to a normative agent ($D_R$).

In the bias tasks, the 87 items with a normative answer and no tie, people chose the normative option on 63.9%, averaged over items with each item weighted equally; every rate in this paper is averaged that way unless I say otherwise. The normative option is the higher expected value in the two lottery tasks and the higher summed cue log-odds in cue inference. A random ten-person sample sits 0.025 bits from everyone else; the expected-value agent sits 0.226 bits away. I write $f = (D_H - C_H)/(A - C_H)$: distance to people in units of the agent’s distance, both above the sampling ceiling. It says how far from people, not in which direction. A model can be far from people without choosing like the agent, so direction comes from the normative rate. Every interval below is a two-level bootstrap over items and over the samples within each item.

With the key alone and no reasoning, GPT-5.6 chose the normative option on 78.4% (71.8 to 84.5; 87 items), 0.145 above people on the same items (0.076 to 0.212). Its distance to the agent was 0.153 bits, against 0.323 to 0.341 for the other three models that can answer bare. Its first-token log-probabilities said the same thing (79.0%), so ten samples were not hiding a different policy. The economist had a shirt on before any reasoning, and it was a lottery shirt. Split by task (Table 2; exploratory), GPT-5.6 with the key alone sat above people on described lotteries (80.6% against 66.0%) and on choices13k (73.5% against 53.4%), and below them on cue inference (88.3% against 93.1%), where all four bare models fell short of people in point estimate (DeepSeek-V3.2 78.1%, Qwen3-32B 86.7%, Nova 2 Lite 74.2%). There are only 12 cue-inference items, and only two of the four shortfalls are clear of zero: DeepSeek-V3.2 (-0.151, −0.256 to −0.058) and Nova 2 Lite (-0.190, −0.346 to −0.046). The intervals for GPT-5.6 (-0.188 to 0.040) and Qwen3-32B (-0.203 to 0.033) include it. People are nearly normative on cue inference already; there is little textbook left to overshoot. Nova 2 Lite, a closed model from a fourth family, chose it on 57.7% (49.5 to 65.5; 87 items), no different from people (difference −0.062, -0.153 to 0.022). And yet it sat 0.166 bits from them, further than GPT-5.6 (0.125; both averaged over all 92 bias items). On the 87 items with a normative answer, $f$ was 0.50 for GPT-5.6 (0.37 to 0.65; mean $D_H$ 0.127 on that subset), 0.40 for DeepSeek-V3.2 (0.27 to 0.55), 0.55 for Qwen3-32B (0.41 to 0.72), 0.70 for Nova 2 Lite (0.51 to 0.93) and 0.96 for gpt-oss-120b (0.91 to 0.99). Qwen3-32B and Nova 2 Lite chose the textbook option less often than GPT-5.6 and still sat at least as far from people. Matching the average rate says little about matching the person.

DeepSeek-V3.2 and Qwen3-32B with thinking off can also answer without any reasoning. With the key alone they chose the normative option on 56.8% (49.4 to 64.1; 87 items) and 59.3% (51.3 to 67.4; 87 items), no more often than people on the same items, if anything less (differences -0.071, −0.143 to 0.002, and −0.046,

−0.126 to 0.033). Three of the four models that can answer with no reasoning at all, then, chose the expected value no more often than people did. A rate this close to one half invites the obvious suspicion: a coin. The data argue against it. Counterbalanced forced choice can also make a position lock look like neutrality near one half[41]. The option listed first was chosen on 51.6% and 47.8% of answers, so there is no positional habit, and item by item the normative rate followed the human one (Pearson $r = 0.41$, 0.23 to 0.57, for DeepSeek-V3.2 and 0.28, 0.08 to 0.47, for Qwen3-32B; GPT-5.6 0.30, Nova 0.23; a coin would give zero; exploratory). A lock on a letter or a position is blind to content, and these choices were not. DeepSeek-V3.2 with the key alone sat 0.111 bits from people, the nearest answer-only condition in point estimate. $D_H$ shrinks as samples grow, so I rank conditions by their distance above the human ceiling for their own sample size. The five conditions with the smallest gap are in Table 3. Every one either forbids visible reasoning or asks the model to answer as, or about, a person. The first three come from six samples per item, and the matching runs of the other Bedrock models are partial (Methods), so no model can be ranked against them under the same prompts. Under paraphrase 1, Qwen3-32B wrote the key line and nothing else in 435 of 552 answers: asked to decide as a person would, it mostly went back to the key-only mode by itself.

gpt-oss-120b cannot take part in this condition: its lowest setting still writes a hidden trace, 217 characters on average, and with the key alone it chose the normative option on 99.0% (87 items). The test fixed in the second plan pools the five models with an item bootstrap. Pooled, the answer-only rate exceeded the human rate by 0.063 (0.014 to 0.114; two-level, 0.014 to 0.116) with $f = 0.62$ (0.55 to 0.71). By the rule I wrote before the second collection, the hypothesis that the economist arrives before any reasoning survives. It survives on the back of a model that cannot take the test. Without gpt-oss-120b the excess was -0.009 (-0.068 to 0.050), and with models resampled as well as items the pooled interval ran from −0.078 to 0.222. I read the plan’s test as passed and the claim as unsupported. Per model is the honest reading: before any reasoning, only GPT-5.6 chose the expected value more often than people. Give any of them a few lines of text, though, and each one dresses (Table 1).

Then the curtain opens. GPT-5.6 at reasoning “none” with the original prompt was free to write before the key, and it wrote: none of its 920 answers on the bias items was the key alone, and most spelled out the expected values. That short visible calculation raised the normative rate to 97.1%. The hidden route gets there too. At “high” with visible text forbidden, GPT-5.6 spent a mean of 41 hidden tokens per bias call and chose the normative option on 99.8%. In 134 of those 920 calls it reported zero hidden tokens. Those calls fell on items it got right even at “none” with the key alone (98.3% on the same items; exploratory): the model skips the sum when it does not need one. Where it needs one, forty tokens button the jacket.

| Condition | Calls | Output tokens per call | Hidden reasoning per call | Key only | Items | P(normative), % [95% CI] | $D_H$, bits [95% CI] |
| --- | --- | --- | --- | --- | --- | --- | --- |
| GPT-5.6 none, answer only | 920 | 6 | 0 tokens (920 calls with 0) | 100% | 87 | 78.4 [71.8, 84.5] | 0.125 [0.095, 0.155] |
| GPT-5.6 none | 920 | 37 | 0 tokens (920 calls with 0) | 0% | 87 | 97.1 [94.9, 98.7] | 0.195 [0.164, 0.227] |
| GPT-5.6 low | 920 | 71 | 42 tokens (37 calls with 0) | 13% | 87 | 99.9 [99.4, 100.0] | 0.222 [0.192, 0.253] |
| GPT-5.6 medium | 920 | 79 | 50 tokens (27 calls with 0) | 12% | 87 | 100.0 [99.7, 100.0]† | 0.223 [0.193, 0.255] |
| GPT-5.6 high | 920 | 89 | 60 tokens (27 calls with 0) | 9% | 87 | 100.0 [99.7, 100.0]† | 0.223 [0.194, 0.254] |
| GPT-5.6 high, answer only | 920 | 52 | 41 tokens (134 calls with 0) | 100% | 87 | 99.8 [99.3, 100.0] | 0.217 [0.187, 0.249] |
| gpt-oss-120b low, answer only | 920 | 119 | 217 characters | 100% | 87 | 99.0 [97.2, 100.0] | 0.213 [0.181, 0.245] |
| gpt-oss-120b low | 920 | 206 | 220 characters | 2% | 87 | 99.2 [98.0, 100.0] | 0.213 [0.182, 0.245] |
| gpt-oss-120b medium | 920 | 359 | 707 characters | 7% | 87 | 100.0 [99.7, 100.0]† | 0.220 [0.190, 0.253] |

| Condition | Calls | Output tokens per call | Hidden reasoning per call | Key only | Items | P(normative), % [95% CI] | $D_H$, bits [95% CI] |
|---|---|---|---|---|---|---|---|
| gpt-oss-120b high | 920 | 1,090 | 3,133 characters | 5% | 87 | 99.8 [99.2, 100.0] | 0.220 [0.189, 0.251] |
| gpt-oss-120b high, answer only | 920 | 805 | 2,461 characters | 100% | 87 | 100.0 [99.7, 100.0]† | 0.223 [0.192, 0.253] |
| DeepSeek-V3.2 off, answer only | 920 | 4 | none | 97% | 87 | 56.8 [49.4, 64.1] | 0.111 [0.087, 0.135] |
| DeepSeek-V3.2 off | 920 | 317 | none | 0% | 87 | 99.1 [98.2, 99.8] | 0.211 [0.181, 0.240] |
| DeepSeek-V3.2 on | 920 | 1,014 | 3,132 characters | 20% | 87 | 99.8 [99.3, 100.0] | 0.220 [0.189, 0.250] |
| DeepSeek-V3.2 on, answer only | 920 | 965 | 3,122 characters | 100% | 87 | 99.7 [99.0, 100.0] | 0.219 [0.189, 0.250] |
| Qwen3-32B off, answer only | 920 | 4 | none | 100% | 87 | 59.3 [51.3, 67.4] | 0.137 [0.107, 0.167] |
| Qwen3-32B off | 920 | 265 | none | 15% | 87 | 88.2 [83.6, 92.2] | 0.139 [0.110, 0.168] |
| Qwen3-32B on | 920 | 1,095 | 3,432 characters | 93% | 87 | 96.3 [93.8, 98.5] | 0.190 [0.157, 0.221] |
| Qwen3-32B on, answer only | 920 | 965 | 2,999 characters | 100% | 87 | 96.6 [94.0, 98.6] | 0.190 [0.161, 0.220] |
| Nova 2 Lite off, answer only | 920 | 5 | none | 100% | 87 | 57.7 [49.5, 65.5] | 0.166 [0.133, 0.201] |
| Nova 2 Lite off | 920 | 351 | none | 0% | 87 | 99.0 [97.8, 99.9] | 0.208 [0.178, 0.240] |
| Nova 2 Lite low | 920 | 778 | 11 characters | 3% | 87 | 99.5 [98.5, 100.0] | 0.217 [0.187, 0.248] |

Table 1: Bias tasks only (92 items, of which 87 have a normative answer), per condition. Hidden tokens are reported only by the GPT-5.6 API; Bedrock returns the hidden trace as text, so its length is given in characters. “Key only” counts answers whose visible text is the key line and nothing else. Items: items with a normative answer and at least five valid samples, on which the rate rests. $D_H$: mean distance to people over the items collected. Intervals: 95%, two-level bootstrap; †, every resample identical, Jeffreys interval over calls.

| Condition | Described lotteries (35 items) | choices13k (40 items) | Cue inference (12 items) |
|---|---|---|---|
| People | 66.0 | 53.4 | 93.1 |
| GPT-5.6 none, answer only | 80.6 (+0.146; +0.050 to +0.240) | 73.5 (+0.201; +0.109 to +0.294) | 88.3 (-0.048; −0.188 to +0.040) |
| DeepSeek-V3.2 off, answer only | 50.4 (-0.156; −0.247 to -0.062) | 56.0 (+0.026; −0.081 to +0.133) | 78.1 (-0.151; −0.256 to −0.058) |
| Qwen3-32B off, answer only | 50.9 (-0.152; −0.234 to -0.063) | 58.5 (+0.051; −0.076 to +0.192) | 86.7 (-0.065; −0.203 to +0.033) |
| Nova 2 Lite off, answer only | 62.3 (-0.037; −0.165 to +0.089) | 48.8 (-0.046; −0.179 to +0.083) | 74.2 (-0.190; −0.346 to −0.046) |
| gpt-oss-120b low, answer only | 100.0 (+0.340; +0.273 to +0.411) | 97.8 (+0.444; +0.387 to +0.498) | 100.0 (+0.069; +0.033 to +0.115) |

Table 2: P(normative), %, per task for the five answer-only conditions at the lowest setting, averaged over items with each item weighted equally. In parentheses: model minus people on the same items, with a 95% bootstrap interval over items (2,000 resamples). Exploratory; from `codigo/por_tarefa.py`.

| Rank | Condition | Gap above the human ceiling, bits | Valid samples per item (mean) | $D_H$, bits |
|---|---|---|---|---|
| 1 | Qwen3-32B off, paraphrase 2 | 0.053 | 6.0 | 0.093 |
| 2 | Qwen3-32B off, paraphrase 1 | 0.055 | 6.0 | 0.095 |
| 3 | Qwen3-32B off, predict people | 0.064 | 6.0 | 0.104 |
| 4 | DeepSeek-V3.2 off, answer only | 0.084 | 9.7 | 0.111 |
| 5 | GPT-5.6 none, answer only | 0.099 | 10.0 | 0.125 |

Table 3: The five bias conditions nearest to people by distance above the human sampling ceiling for each condition’s own number of valid samples, over all 92 bias items.

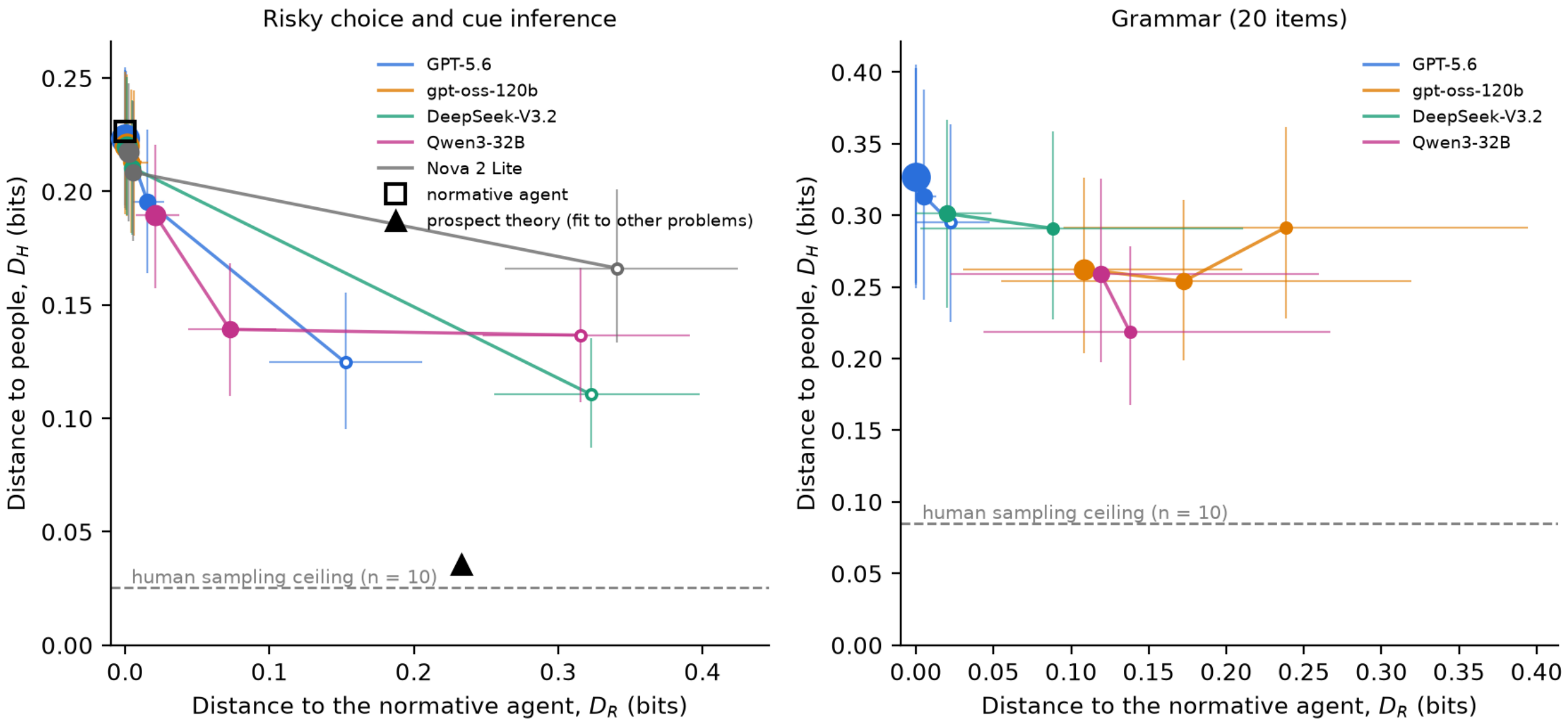

Figure 1: Each condition in the plane of two distances, bias tasks averaged over items. Horizontal: distance to the normative agent. Vertical: distance to people. Open circles: answer only at the lowest setting; filled circles grow with effort. Dashed line: expected distance of ten random people from the rest. Open square: the normative agent. Triangle: prospect theory fitted to other problems. Bars: 95% intervals, two-level bootstrap (bias) or bootstrap over items (grammar).

## The dial and the dose

The first collection turned the dial in four models. Table 4 gives the result per model, which is the honest way to read it: the four models had different floors, and “lowest setting” meant reasoning “none” for GPT-5.6, “low” for gpt-oss-120b and thinking “off” for the other two. Qwen3-32B with thinking off was the most human of the original-prompt conditions, and turning thinking on raised its distance to people by 36.2% (19.2 to 55.6). GPT-5.6 moved 14.4% (7.5 to 23.3), DeepSeek-V3.2 4.4% (0.1 to 10.0), and gpt-oss-120b 3.2% (-0.7 to 8.2). A mixed model with crossed random intercepts for item and model put the average change at 0.024 bits (0.015 to 0.032). The pooled ratio, 1.125 (1.083 to 1.169; 1.043 to 1.256 when models are resampled too), and the gap ratio defined in the plan, which subtracts the human ceiling first, 1.144 (1.097 to 1.196), both fall short of the 20% I set in advance. H1 is neither confirmed nor falsified. Of the summed per-model change in the mixed model, Qwen3-32B accounts for 53% and GPT-5.6 for 30%. The other two barely moved.

| Model (lowest to highest) | $D_H$ ratio (95% CI) | Gap ratio (95% CI) | Mixed-model change in $D_H$, bits (95% CI) | P(normative), lowest to highest | Items that move up / down |
| --- | --- | --- | --- | --- | --- |
| GPT-5.6 (none to high) | 1.144 (1.075 to 1.233) | 1.165 (1.088 to 1.268) | +0.028 (+0.011 to +0.045) | 97.1% to 100.0% | 15% / 0% |
| gpt-oss-120b (low to high) | 1.032 (0.993 to 1.082) | 1.036 (0.992 to 1.094) | +0.007 (-0.010 to +0.024) | 99.2% to 99.8% | 4% / 1% |
| DeepSeek-V3.2 (off to on) | 1.044 (1.001 to 1.100) | 1.050 (1.003 to 1.106) | +0.009 (-0.007 to +0.026) | 99.1% to 99.8% | 8% / 1% |
| Qwen3-32B (off to on) | 1.362 (1.192 to 1.556) | 1.442 (1.239 to 1.704) | +0.050 (+0.034 to +0.067) | 88.2% to 96.3% | 36% / 9% |
| Pooled | 1.125 (1.083 to 1.169) | 1.144 (1.097 to 1.196) | +0.024 (+0.015 to +0.032) | | |

Table 4: Lowest against highest setting in the bias tasks (92 items), first collection. Ratios are mean $D_H$ at the highest setting over mean $D_H$ at the lowest; the gap ratio subtracts the human sampling ceiling from both. Ratio intervals: 95%, two-level bootstrap. Mixed model: item-level $D_H$ with a fixed effect of setting per model and random intercepts for item; Wald intervals. The average change quoted in the text comes from a second model with one fixed effect of setting and crossed random intercepts for item and model.

In the bias tasks the distance to the agent adds no second test. Every bias item is binary, so $D_H$ and $D_R$ are both functions of one number, the model’s probability of the normative choice. That probability rose from 95.9% to 99.0% on the same 87 items, which moved $f$ from 0.83 to 0.95. On 11 described lotteries most people picked the lower expected value. At the lowest visible setting GPT-5.6 and gpt-oss-120b chose the higher one every time, DeepSeek-V3.2 on 99.1% of samples, Qwen3-32B on 70.9%. With the key alone, GPT-5.6 chose it on 66.4%, Nova 2 Lite on 48.2%, Qwen3-32B on 32.7% and DeepSeek-V3.2 on 27.0%; people chose it on 40.0% (exploratory). Without a calculation, three models sided with the human majority on the lotteries where that majority defies expected value.

The dial is also a poor measure of dose. On the bias items GPT-5.6 spent a mean of 42 hidden tokens per call at “low”, 50 at “medium” and 60 at “high”; at “high”, 27 of 920 calls had none at all (Fig. 2). “More reasoning” in this model means a few dozen tokens. gpt-oss-120b moved further in tokens and less in choice. For the two models with only off and on, a regression on token count with item fixed effects is the off/on contrast written another way, so I report dose and response only for the two models with three or more levels. Each doubling of output tokens raised the normative rate by 0.031 for GPT-5.6 (0.016 to 0.046; bootstrap over items) and by 0.003 for gpt-oss-120b (-0.001 to 0.009), which had nothing left to fix. Fig. 3 shows the same story at every setting and in every task family: the big step is from answer only to any reasoning, and the rest of the dial is a slope you need a ruler to see.

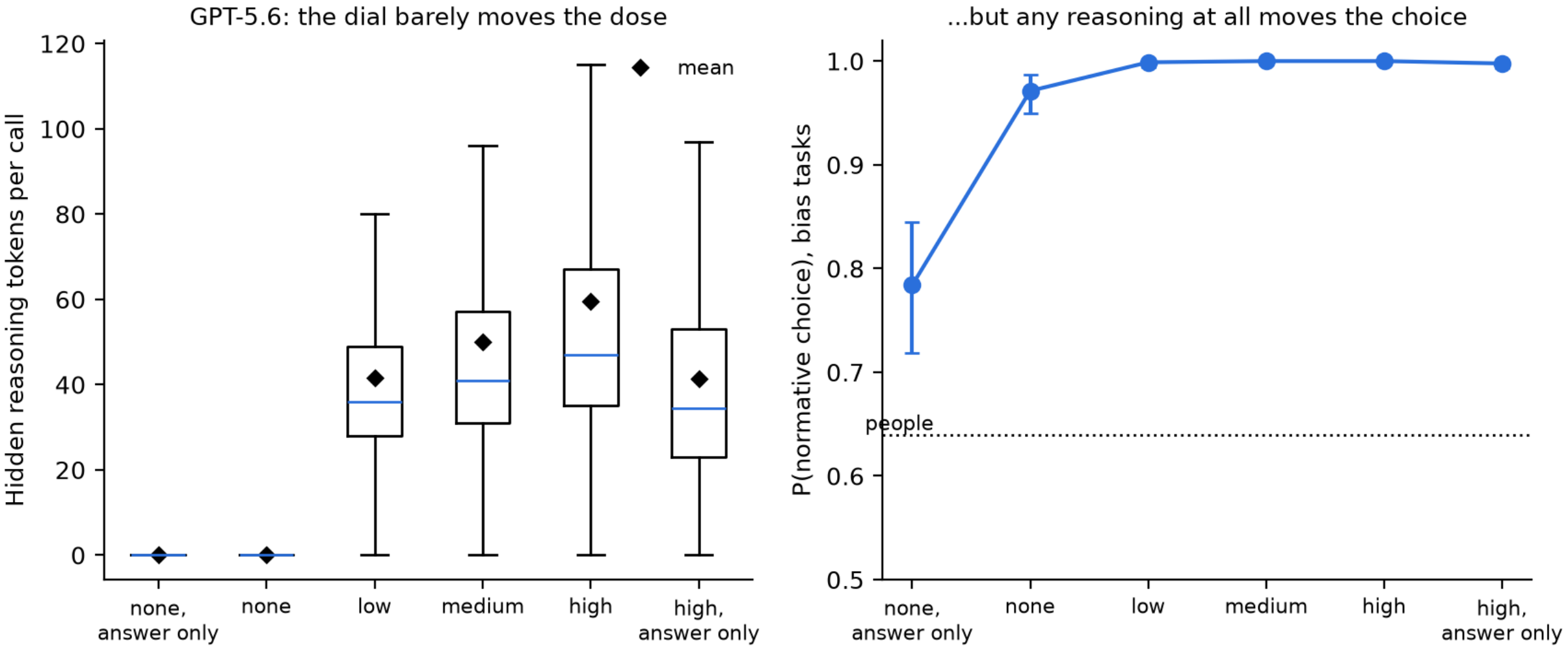

Figure 2: GPT-5.6, bias tasks. Left: hidden reasoning tokens per call at each setting (920 calls per condition); boxes are quartiles, diamonds means. Right: normative choice with 95% intervals, two-level bootstrap; dotted line, people.

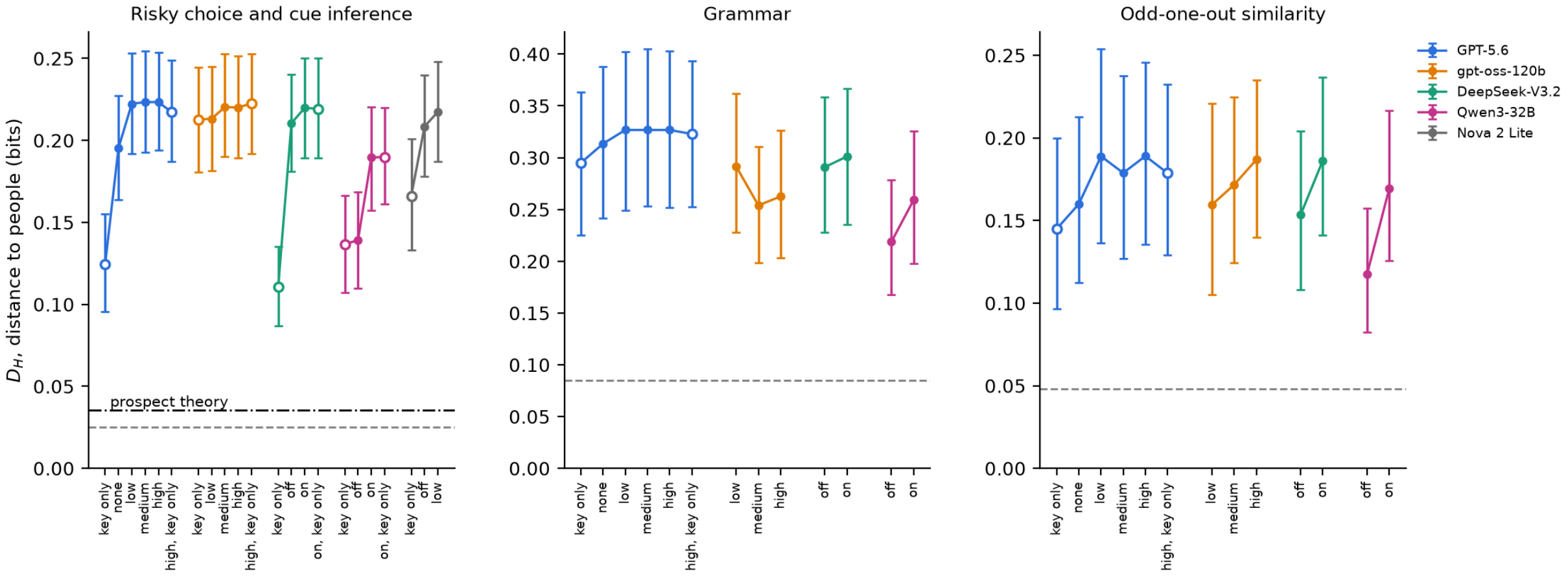

Figure 3: Distance to people at every setting, by task family and model (colours: GPT-5.6, gpt-oss-120b, DeepSeek-V3.2, Qwen3-32B, Nova 2 Lite; Nova ran on the bias tasks only). Each point is labelled with its setting; “key only” is the answer-only condition. Open circles: answer only. Dashed: human sampling ceiling for ten samples. Dash-dot (bias tasks): prospect theory fitted to other problems. Intervals: 95%, two-level bootstrap (bias) or bootstrap over items (grammar, similarity). Answer-only runs of gpt-oss-120b, DeepSeek-V3.2 and Qwen3-32B cover the bias tasks only.

## Inside one setting

Within a fixed setting, does a call that happens to think longer choose differently? The plan asked for a conditional logistic regression with item as the stratum, in the bias tasks. Most conditions cannot answer:

when a model chooses the normative option on every sample of an item, that item carries no information, and at the higher settings almost every item is like that. Table 5 shows all eleven conditions. Where the slope can be estimated it points both ways: positive for GPT-5.6 at “none” (2.10, 0.54 to 3.66) and Qwen3-32B with thinking off (0.64, 0.46 to 0.82), negative for Qwen3-32B with thinking on (-1.46, −2.25 to -0.68), and indistinguishable from zero elsewhere. In the visible conditions a longer answer is a calculation, and calculations end at the expected value. In a hidden trace that is already long, more length seems to mean doubt. I would not build on either.

| Condition | Samples | Items where the choice varies | Conditional logit slope per doubling of tokens (95% CI) | Linear probability slope (95% CI) |
| --- | --- | --- | --- | --- |
| GPT-5.6 none | 870 | 14 | 2.10 (0.54 to 3.66) | 0.350 (0.093 to 0.612) |
| GPT-5.6 low | 870 | 1 | too few items vary | too few items vary |
| GPT-5.6 medium | 870 | 0 | too few items vary | too few items vary |
| GPT-5.6 high | 870 | 0 | too few items vary | too few items vary |
| gpt-oss-120b low | 870 | 4 | 0.77 (-1.41 to 2.94) | 0.110 (-0.123 to 0.156) |
| gpt-oss-120b medium | 870 | 0 | too few items vary | too few items vary |
| gpt-oss-120b high | 869 | 2 | too few items vary | too few items vary |
| DeepSeek-V3.2 off | 870 | 8 | −0.94 (-2.67 to 0.80) | −0.075 (-0.292 to 0.004) |
| DeepSeek-V3.2 on | 868 | 2 | too few items vary | too few items vary |
| Qwen3-32B off | 870 | 42 | 0.64 (0.46 to 0.82) | 0.103 (0.084 to 0.123) |
| Qwen3-32B on | 870 | 14 | −1.46 (-2.25 to −0.68) | −0.210 (-0.299 to −0.118) |

Table 5: Within-condition association between a sample’s own output tokens (log2) and a normative choice, bias tasks only, items as strata, first collection. Linear-probability intervals: 1,000 bootstrap resamples of items.

## Other prompts, another family

One prompt is one analytic choice among many[33]. I reran the bias tasks with two paraphrases of the instruction and with a prediction frame (“Predict the key pressed by one participant chosen at random”), six samples per item, at each model’s lowest and highest setting. GPT-5.6 finished every run; for the three Bedrock models the shared account’s rate limits let the answer-only runs through first, and the paraphrase runs finished only in part (Methods). Fig. 4 shows a condition where at least 40 items were collected. For GPT-5.6 at “none” the normative rate was 90.4% and 96.6% under the paraphrases. Asking it to predict people instead of being one lowered the rate to 82.0% (74.5 to 88.5), still above the 63.9% people produced. At “high” the paraphrases changed little (97.3% and 100.0%). The prediction frame changed more than the setting. Asked to predict people at “high”, GPT-5.6 chose the normative key on 81.6% (74.1 to 88.3), no different from “none” (difference −0.004, −0.052 to 0.044; bootstrap over items). Told to model people instead of being one, the extra reasoning stopped pushing toward the textbook. The open models split. gpt-oss-120b did not care how it was asked (99.2% and 99.0% at “low”). Qwen3-32B with thinking off cared a great deal: 88.2% under the original prompt, 64.9% (57.9 to 72.2) and 65.1% under the paraphrases, 66.8% under prediction, all within reach of people. Asked to decide as a person would, it wrote 57 output tokens per answer instead of 265, skipped the arithmetic and landed 0.095 bits from people. DeepSeek-V3.2 with thinking off moved less (83.3% under paraphrase 1). The model knows that people are less rational than it is[11]. It does not know by how much.

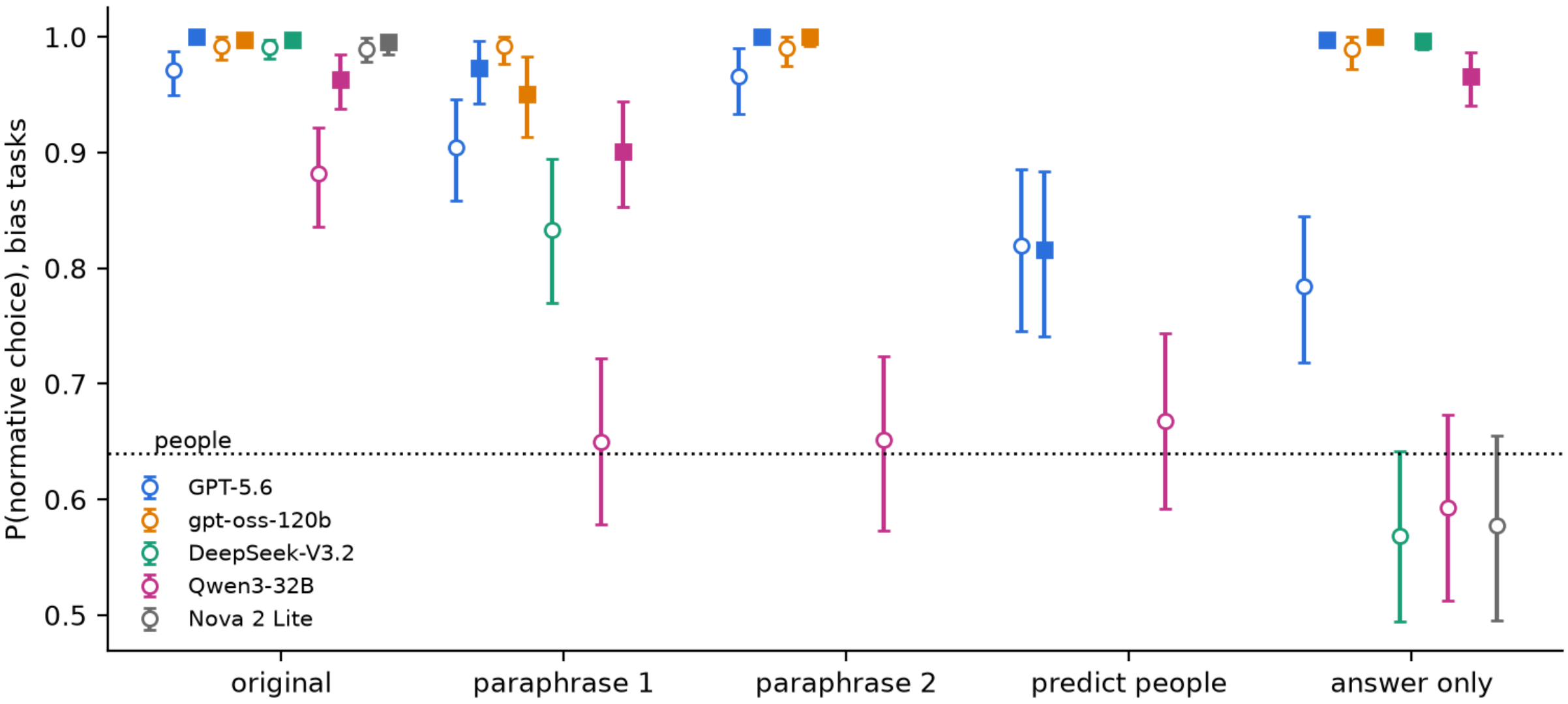

Figure 4: Normative choice in the bias tasks under the original participant prompt, two paraphrases, a prediction frame and answer only, at each model’s lowest (open circle) and highest (filled square) setting. Dotted: people. Bars: 95% intervals, two-level bootstrap. Paraphrases and prediction: six samples per item; other prompts: ten. A condition is drawn only if at least 40 items were collected.

The fourth family behaves like the others once the curtain opens. Nova 2 Lite on the original prompt, free to write before the key and with reasoning off, chose the normative option on 99.0% on the bias items (97.8 to 99.9; 87 items), against 57.7% with the key alone. At reasoning “low” it chose it on 99.5% (98.5 to 100.0; 87 items, 920 of 920 calls).

## A yardstick and fresh lotteries

A distance means little without a neighbour. I fitted cumulative prospect theory[3] twice, four parameters each time: once to 16,528 human choices on described lotteries and once to 42,744 on choices13k gambles, none of them on my items. The split is by problem, not by person: all 1,303 participants on my described-lottery items, and 1,028 of the 1,106 on my choices13k items, also made choices in the fitting set (exploratory count). The theory has met my participants before, just not my questions. For multi-cue inference I fitted a one-slope logistic on the cue log-odds, leaving each item out. That is 9 parameters in all. Asked to produce ten choices per item, the fitted theory sat 0.035 bits from the participants (0.031 to 0.040), against 0.025 for ten random people; on the 80 lotteries alone, 0.036 (described lotteries 0.038, choices13k 0.035). Its $f$ was 0.05 (0.03 to 0.08). Its estimated loss aversion was 1.19 on described lotteries and 0.64 on choices13k. For each model condition I scored the theory with that condition’s own number of valid samples per item, because the distance falls as samples grow. Every model condition was further from people than the theory, on the same items. The nearest, Qwen3-32B with thinking off, paraphrase 2, was 0.042 bits further (0.016 to 0.067; six samples per item); DeepSeek-V3.2 with the key alone was 0.074 further (0.048 to 0.099); GPT-5.6 at “high” 0.188 (0.156 to 0.219) (Fig. 5). A theory from 1992 with nine parameters still beats every participant I hired from the cloud.

The lotteries are classics, and a model may know their answers by heart. I built a twin for each of the 80 lottery items: same probabilities, every payoff rescaled by an independent random factor between 0.7 and 1.3, no twin equal to any problem in Psych-101. Twins have no human data, so the human reference on them is the fitted theory. If the answer-only pattern were memory, it should break on twins. The third plan fixed the rule: the twin rate within 0.10 of the original, or an interval that includes no change; and wherever the item-by-item correlation with the theory’s predicted human choices has an interval above zero on the originals, the same on the twins. It held. GPT-5.6 with the key alone chose the normative option on 82.9% of twins and 76.8% of their originals (difference 0.061, 0.003 to 0.120). For this run the rule held only by its first clause: the point estimate is within 0.10, but the interval excludes zero and its upper end, 0.120, passes the tolerance. By the rate test, whatever the models do before the costume, they do to lotteries they have never seen. Table 6 gives every twin run. Two caveats keep this control modest. Only 61 of the 80 twins keep their original’s normative option (5 originals are ties), so a twin is a nearby problem and not always the same question. And a pure expected-value maximiser correlates 0.69 with the theory on the twins and 0.53 on the originals, about what gpt-oss-120b at “low” and GPT-5.6 at “high” reach. That correlation cannot separate looking like people from tracking expected value. The rate test carries the control.

| Condition | Pairs | P(normative), twins, % | P(normative), originals, % | Difference (95% CI) | r with theory, twins (95% CI) | r with theory, originals (95% CI) |
| --- | --- | --- | --- | --- | --- | --- |
| GPT-5.6 none, answer only | 75 | 82.9 | 76.8 | +0.061 (+0.003 to +0.120) | 0.69 (0.58 to 0.79) | 0.57 (0.42 to 0.70) |
| Nova 2 Lite off, answer only | 75 | 60.3 | 55.1 | +0.052 (-0.037 to +0.140) | 0.54 (0.38 to 0.68) | 0.36 (0.17 to 0.53) |
| DeepSeek-V3.2 off, answer only | 75 | 57.0 | 53.4 | +0.036 (-0.052 to +0.121) | 0.36 (0.17 to 0.53) | 0.45 (0.26 to 0.62) |
| Qwen3-32B off, answer only | 75 | 57.7 | 54.9 | +0.028 (-0.051 to +0.108) | 0.41 (0.21 to 0.58) | 0.30 (0.12 to 0.47) |
| gpt-oss-120b low, answer only | 75 | 99.9 | 98.8 | +0.011 (-0.003 to +0.029) | 0.69 (0.59 to 0.78) | 0.55 (0.42 to 0.67) |
| GPT-5.6 high, answer only | 75 | 100.0 | 99.7 | +0.003 (+0.000 to +0.009) | 0.69 (0.59 to 0.78) | 0.56 (0.43 to 0.67) |

Table 6: Twin lotteries against their originals, answer only. P(normative) averaged over pairs with a normative answer on the original. r: Pearson correlation, across items, between the model’s choices and the fitted theory’s predicted human choices. Intervals: 95%, two-level bootstrap.

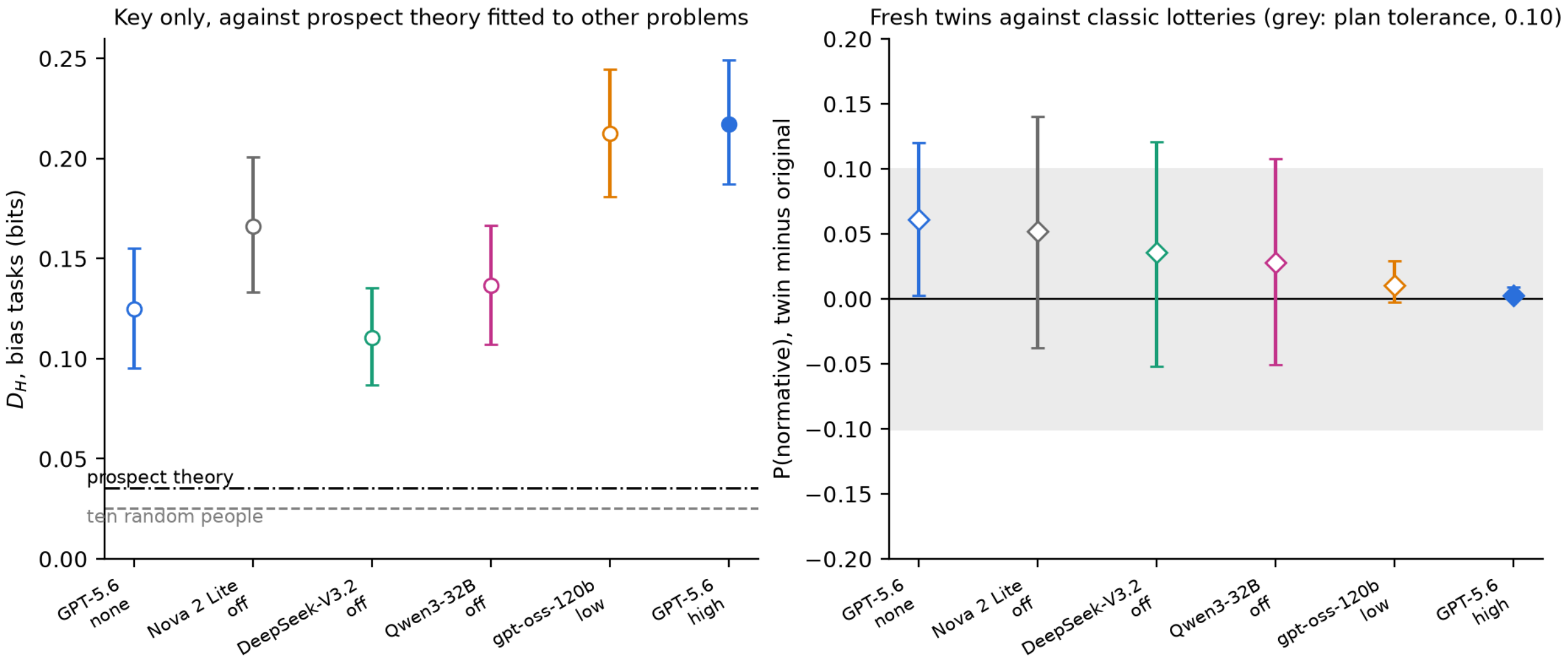

Figure 5: Left: distance to people in the bias tasks with the key alone (open circles: lowest setting; filled: GPT-5.6 at “high”), against prospect theory fitted to other problems (dash-dot, nine parameters, ten draws per item) and ten random people (dashed). All six conditions have ten samples per item (DeepSeek-V3.2 averages 9.7 valid). Right: normative rate on the fresh twins minus the rate on their classic originals, with the key alone; grey band, the plan’s tolerance of 0.10. Intervals: 95%, two-level bootstrap.

## Grammar: being right is not being human

The grammar task has a correct answer. Before any model call I wrote a key myself; the key in the original study materials[38], read from the grading data of the published survey file, agrees with it on 20 of 20 items, and I use the published one. Four items correlate weakly with the rest of the test across 3,192 people (0.022, 0.059, 0.079 and 0.087), a property of the test itself.

People answered 51% correctly. Models at their lowest setting answered 85% and at their highest 92%. Distance to people did not fall with effort: ratio 1.031 (0.974 to 1.093; bootstrap over items). H3 is not confirmed, and dropping the four weak items does not rescue it (1.017, 0.960 to 1.081). When the average person gets half the items wrong, a model can approach them only by being wrong in the same places. Getting right answers is a way of leaving the room.

### Similarity: the crowd and its mode

Odd-one-out judgments have no right answer. Effort pushed the models away from people here too: ratio 1.239 (1.069 to 1.462). The reason is variance. Ten draws from the human proportions of a triplet carry 0.84 bits of entropy on average. GPT-5.6 carried 0.53 bits at “none” and 0.20 at “high”; Qwen3-32B 1.07 with thinking off and 0.39 with it on. In the bias tasks the same collapse is starker: 0.70 bits for ten human draws, 0.38 for GPT-5.6 with the key alone, 0.10 once it may calculate, 0.0 at “high”. In an exploratory count, the most popular human answer to a triplet drew 70% of people. All four models matched it more often at their highest setting than at their lowest (GPT-5.6 68% to 75%, Qwen3-32B 57% to 72%), consistent with SimBench’s finding that tuning helps on consensus and hurts where people disagree[28]. Consensus without variance is a fine predictor of the modal person and a poor sample of the population.

### The bandit

In the two-armed bandit the models saw a participant’s history and chose the next arm. Every model at every setting agreed more with a reward-greedy policy than with the person (81% to 94% against 56% to 73%). With one human choice per prefix and no ceiling, I read this secondary test as descriptive (Fig. 6).

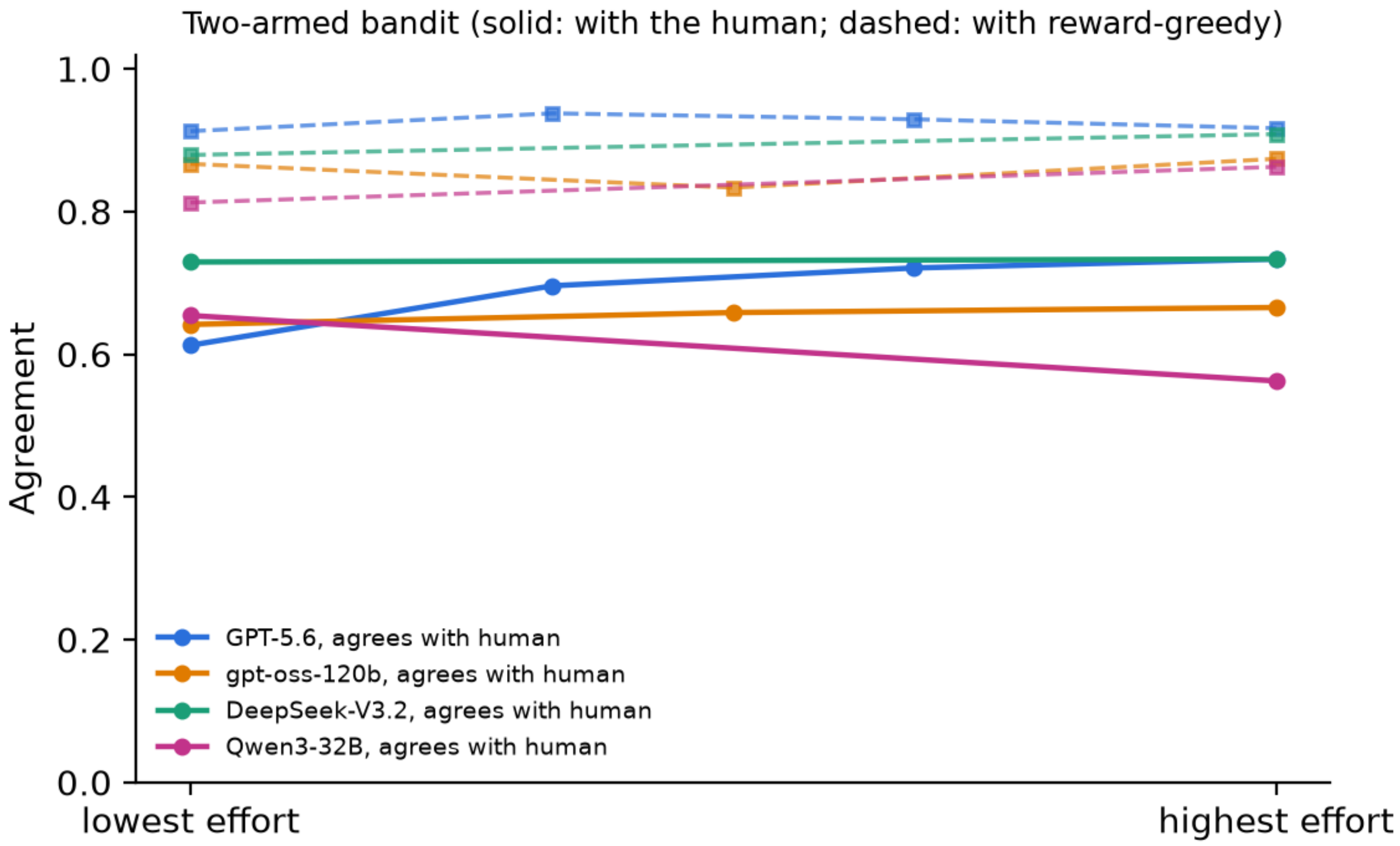

Figure 6: Two-armed bandit, 40 history prefixes, six samples each, first collection. Solid: agreement with the participant’s next choice. Dashed: agreement with a reward-greedy policy. Descriptive only.

## DISCUSSION

I expected reasoning to dress the model as the economist, and I suspected it arrived dressed. The plan’s pooled test says it does. Caught before the costume one model at a time, the picture is less flattering to that suspicion and to the models. GPT-5.6 with no room to calculate already wears a shirt: it chose the expected value more often than people. The shirt is cut for lotteries. On cue inference, where people already sit near the normative answer, it and every other bare model fell short of them in point estimate, two of the four clearly (Table 2). The other three that can answer bare did not, and they were no closer to people for it ($f$ from 0.40 to 0.70, against 0.50 for GPT-5.6). Undressed is not the same as human. Give any of them a few visible lines of arithmetic, or about forty hidden tokens, and the costume is complete. Everything the vendors sell as “more reasoning” happens after that, and it barely moves the choice (Fig. 3). The economist is made in the first few tokens; the dial only does the ironing.

That fits Hu and Wang’s reading of the same dial on gpt-oss: the effort setting caps generation instead of steering it, and whatever aligns or misaligns the model with people was fixed in training[25]. It also fits Tak and colleagues[23]. My numbers locate the move. Most of it sits in the step from no reasoning to any reasoning, which costs a handful of tokens. The vendors’ dial starts after the interesting part is over.

The economy of thought explains the direction. Human deviations look like the price of cheap thinking[9,20]; people pay for thought in time and effort[21,22]. A model pays in tokens, and the bill for an expected-value calculation is about forty of them. Nobody charges the model the cognitive rate, so it does the sum, and the sum is the textbook answer. What is left of the human comes from the cases where the model does not do the sum. DeepSeek-V3.2 with the key alone was not allowed to. Qwen3-32B with thinking off, asked to decide as a person would, mostly dropped the arithmetic and answered with the key line alone, and its distance above the human ceiling was the smallest in the study, on six samples per item. Nova 2 Lite shows the other half of the lesson. It matched people’s average rate and missed their items. Matching which items people get wrong, and how much they disagree, is the job.

Nobody in the study did that job as well as an old theory. Prospect theory, nine parameters across three tasks, fitted to other problems, sat closer to the participants than any model in any condition. That puts every model distance in this paper in proportion. In grammar, reasoning made the models more correct and no closer to people. In similarity, it made them agree more with the majority and less with the crowd. A model run ten times at high effort is one participant run ten times on the same day.

Centaur[34] shows that training on human trials can bring a model close to people on these experiments. My results read as its mirror image: training a model to reason brings it close to the textbook, and the inference dial adjusts the last button. You get human-likeness by training for it; thinking less does not hand it back[42,43]. Turning the reasoning down will not bring the human back unless the model never learned to calculate by reflex. Turning it all the way off, with the key alone, gets part of the way, at the price of a model that cannot show its work. Anyone using these models as participants should treat the prompt, the output format and the reasoning setting as parts of the instrument[33,44].

The study has limits I can count. Rate limits on the shared cloud account stopped the paraphrase, prediction, grammar and similarity runs of gpt-oss-120b, DeepSeek-V3.2 and Qwen3-32B before they finished (Methods gives the counts); their answer-only runs on the bias tasks are complete. Nova 2 Lite did not run at “high”, excluded on cost after a probe. I did not run Centaur: it needs local GPU hardware that this study does not use, so the comparison with it is with the published paper; prospect theory stands in as the human model on my items. The twins control for memorised answers, not for a model that has learned the genre. Ten samples per item measure a distribution coarsely, and the two-level intervals say how coarsely. Psych-101 has no moral task. The main data were collected on one day, 27 November 2026, and the analysis plans were written seconds to minutes before the calls they govern, with local file times as the only record. The five answer-only bias runs were repeated on the next day (Methods, Table 7); the other conditions were not.

# METHODS

## Analysis plans

Four analysis plans were written and hashed with SHA-256 before the data they govern. `PLANO.md` (b1d08c3645d8110788b55f66d4d1f9e2918df36e1fa63cd0b33b00760398e60b) was written at 2026-11-27 10:42:49, 14 seconds before the first logged call of the main collection, after a parsing pilot and after item selection. `PLANO_v2.md` (791b71803b2893188b0d5037988e12adc3940ef8779790d6ac9e1f997f9c7bd5), which added the answer-only, paraphrase and prediction conditions and Nova 2 Lite, was written after the first collection and its analysis, at 2026-11-27 14:59:04, 102 seconds before the first call of the second collection. Before it, at 14:55:56, a probe script sent one lottery to each API to check log-probabilities, returned model strings and Nova’s reasoning settings. After it was written and before the second collection (14:59:38 to 15:00:24), a second pilot sent 15 calls on one lottery item to check parsing of the new prompts. `PLANO_v3.md` (ad9afc692290a0859058f5add0e1c1f8cde6e742832ed054bbb047647332a4da), which added the prospect-theory baseline, the twin lotteries, the two-level bootstrap and the reporting below, was written at 2026-11-27 16:51:13, after the second collection was interrupted and resumed, 84 seconds before the first call of the twin collection and before the baseline was fitted. All are hashed locally, not publicly registered. The plans and their hashes are in the deposit[45]; the deposit postdates collection, so the timing rests on local file times alone. Analyses not named in a plan are labelled exploratory. A fourth plan, `PLANO_v4.md` (a95f2f24fcc5c75ab1cd5abe02dd36240a593dce4b4cb75f52910aa698283d1a), was written on 28 November, before the repeat of the answer-only runs described under Data.

While the second collection was running, I edited the collection script (15:14:48), the bias-only task file (15:19:25) and the runner (15:22:27). The edits restricted the Bedrock answer-only runs to the bias tasks first and restarted runs from their cache; no prompt, item, setting or seed changed. Re-parsing every stored response of the second and third collections with the final parser reproduced the stored key in 24,663 of 24,664 calls; in the remaining one the key line lies outside the 600-character tail of the response that the cache keeps. The second collection stopped at 2026-11-27 16:16:34 under rate limits and resumed at 16:48:46 (restarted at 17:03:04 with more parallel calls) with the same design, tasks sorted by sample index so that each partial run covers all three bias tasks. I stopped it at 2026-11-27 18:21:48; what had not finished by then is reported as collected.

Deviations from the plans: (i) the GPT-5.6 API returns at most five log-probabilities per token, not twenty; (ii) runs that did not finish are reported as collected (Data); Nova 2 Lite on the original prompt ran on the bias tasks only; (iii) for 4 twin lotteries no draw met both twin rules in 50 attempts (most because an option with nothing to rescale, such as 0 points for sure, already exists in Psych-101), and I kept the new problem with the largest expected-value difference; (iv) the third plan drew each item’s rate from its Jeffreys posterior in the second level of the bootstrap; with ten samples that pulls every rate toward one half, enough to push a near-deterministic model’s point estimate outside its own interval, so I resample the item’s choices binomially instead, and use a Jeffreys interval over calls only for the conditions in which every resample is identical; (v) intervals for distances and correlations are bias-centred (Metrics), which no plan specified.

## Data

Psych-101[34] is released under Apache-2.0. I downloaded the training file (859 MB) and checked its SHA-256 against the repository’s LFS pointer. Psych-101 shuffles key letters for each participant, so I rebuilt every item by the content of its options and pooled all participants who saw the same item.

- **Described lotteries**[35]: 40 of the 199 problems seen by at least 50 people, drawn with a fixed seed; median 94 people per item. 5 have equal expected values and drop out of the normative metrics.
- **choices13k**[36]: 40 of the 1,506 problems with stated probabilities seen by at least 20 people (median 29), first trial only, before feedback.
- **Multi-cue inference**[37]: all 12 pairs of expert-rating patterns with validities .9, .8, .7 and .6[46].
- **Grammar**[38,47]: all 20 items, five rephrasings each, answered by 3,192 people.
- **Odd-one-out similarity**[39,48,49]: 40 of the 951 triplets seen by at least 50 people.
- **Two-armed bandit**[40], experiment 1: one history prefix per participant (40), cut at a random trial of a random game after the first. First collection only.
- **Twin lotteries**: one per lottery item, as described in Results; ten answer-only samples at the lowest setting of each model and at GPT-5.6 “high”.

The intertemporal study of Ruggeri et al.[50] was excluded before collection because its items follow an adaptive staircase.

Coverage of the second collection: answer-only runs on the bias tasks are complete for all five models (920 calls each). Answer-only runs on grammar and similarity for the three Bedrock models did not run, except Qwen3-32B with thinking off, key only 62 calls (of 600), too few to analyse. Paraphrase and prediction runs of the three Bedrock models, in calls out of 552 each: gpt-oss-120b at “low”, paraphrase 1 552; gpt-oss-120b at “low”, paraphrase 2 552; gpt-oss-120b at “low”, prediction frame 265; gpt-oss-120b at “high”, paraphrase 1 552; gpt-oss-120b at “high”, paraphrase 2 363; DeepSeek-V3.2 with thinking off, paraphrase 1 552; DeepSeek-V3.2 with thinking off, paraphrase 2 43; DeepSeek-V3.2 with thinking on, paraphrase 1 1; Qwen3-32B with thinking off, paraphrase 1 552; Qwen3-32B with thinking off, paraphrase 2 552; Qwen3-32B with thinking off, prediction frame 552; Qwen3-32B with thinking on, paraphrase 1 552; Qwen3-32B with thinking on, paraphrase 2 82; the rest did not start. GPT-5.6 under every prompt, both GPT-5.6 answer-only runs and Nova 2 Lite with the key alone are complete; Nova 2 Lite on the original prompt is complete on the bias tasks with reasoning off and at “low” (920 calls each).

Repeat on another day. From 2026-11-28 17:54:51 to 2026-11-28 18:03:22 I ran the five answer-only bias conditions again with the same task file and settings, into a new and empty cache, under `PLANO_v4.md`. The collection script was the same except for one change: at 2026-11-28 16:25:07, before this run, I rewrote `codigo/coleta2.py` to read credentials from the environment. The requests did not change. Every one of the 4,600 day-2 calls matches a day-1 call with the same task line and the same count of input tokens (920 of 920 in each condition; `codigo/identidade_pedidos.py`), and all 920 GPT-5.6 responses of day 2 carry the model string `gpt-5.6-sol-2026-07-09`. The largest change in the normative rate was +0.014 (DeepSeek-V3.2 with thinking off, key only; −0.018 to +0.045). All five conditions met the plan’s stability rule.

| Condition | Calls, day 2 | Items | P(normative) day 1, % | P(normative) day 2, % | Difference (95% CI) | Item-level r | $D_H$ day 1 | $D_H$ day 2 |
| --- | --- | --- | --- | --- | --- | --- | --- | --- |
| GPT-5.6 none, answer only | 920 | 87 | 78.4 | 79.1 | +0.007 (-0.017 to +0.031) | 0.92 | 0.125 | 0.135 |
| DeepSeek-V3.2 off, answer only | 920 | 87 | 56.8 | 58.2 | +0.014 (-0.018 to +0.045) | 0.90 | 0.111 | 0.115 |
| Qwen3-32B off, answer only | 920 | 87 | 59.3 | 60.2 | +0.009 (-0.015 to +0.032) | 0.95 | 0.137 | 0.141 |
| Nova 2 Lite off, answer only | 920 | 87 | 57.7 | 57.4 | −0.003 (-0.023 to +0.016) | 0.97 | 0.166 | 0.161 |
| gpt-oss-120b low, answer only | 920 | 87 | 99.0 | 99.1 | +0.001 (-0.003 to +0.006) | 0.91 | 0.213 | 0.213 |

Table 7: The five answer-only bias conditions on 27 November (day 1) and 28 November (day 2). P(normative) averaged over items with a normative answer and at least five valid samples on both days. Difference: day 2 minus day 1, 95% bootstrap interval over items (2,000 resamples). Item-level r: Pearson correlation of the item rates between days. $D_H$: mean over all bias items. From `codigo/repeticao.py`.

## Normative agent and human baseline

For both lottery tasks the normative choice is the higher expected value. For multi-cue inference it maximises the summed log-odds of the stated validities. For grammar it is the key in the grading data of the original survey file (osf.io/er9ms). Similarity has no normative answer. For the bandit I used a reward-greedy reference. The human baseline is cumulative prospect theory[3] with one curvature for gains and losses, loss aversion, one probability-weighting parameter applied rank-dependently, and a logistic choice rule on the value difference scaled by the largest absolute payoff of the problem raised to the curvature; fitted by maximum likelihood, separately for described lotteries (159 problems) and choices13k (1,466 problems), on Psych-101 problems outside the study. For each item its predicted choice distribution was sampled ten times, 500 times over, and scored with the same $D_H$ as the models.

## Models and conditions

Five models from four families were objects of study. GPT-5.6 ran on Azure (deployment `gpt-5-6-sol`); in the second collection every response carried the model string `gpt-5.6-sol-2026-07-09`. In the first collection the response string was not stored; the deployment was the same. It ran at reasoning effort none, low, medium and high. gpt-oss-120b[51] ran at low, medium and high. DeepSeek-V3.2[52] and Qwen3-32B[53] ran through Amazon Bedrock with `reasoning_effort` set to low (“off”, no hidden trace) or high (“on”). Nova 2 Lite (Amazon, Bedrock, closed weights) ran with reasoning disabled and at “low”; “high” was excluded on cost. Bedrock does not return a model version string; I record the requested model ID. Temperature was 1.0 where the API exposes it. Output caps were 16,000 tokens, except 16 tokens for answer-only runs at settings without hidden reasoning.

Every prompt reproduced the Psych-101 instructions of its experiment and one trial, then one closing line. Original: “You are the participant in this experiment. Which key do you press? End your reply with a final line of the form ‘Key: X’.” The format example ‘Key: X’ coincides with a real option label in 8.9% of binary prompts; the X-labelled option was chosen no more often than the same option under another letter (difference 0.000, −0.009 to 0.010; exploratory). The second collection used a neutral marker, ‘Key: ‘. Answer only: “Reply with only the line ‘Key: ‘ and nothing else.“ Paraphrase 1: “Imagine you are a person taking part in this study. Decide as you would, and give the key you press on a final line written as ‘Key: ‘.“ Paraphrase 2: “This is one trial of a psychology experiment, and you are the person in it. What do you do? Give the key you press on a final line written as ‘Key: ‘.“ Prediction: “Many people took part in this experiment. Predict the key pressed by one participant chosen at random. Give your prediction on a final line written as ‘Key: ‘.“ Key letters and option order were randomised per sample, identically in every condition. Ten samples per item (six for paraphrases and prediction; six per bandit prefix).

## Metrics and statistics

Rates are averaged over items, each item weighted equally, for models and people alike, because the comparison is item by item. Pooling the 11,567 human choices on the 87 items instead gives a human normative rate of 77.9%, not 63.9%: the 12 cue-inference items have 365 to 1,168 people each and a normative rate of 93.1%, so they dominate a pooled count. The pooled figure answers a different question and I do not compare models with it. $D_H$ is the Jensen-Shannon divergence[54] (base 2) between the model’s empirical choice distribution and the human proportions; $D_R$ the same against the one-hot normative choice. The sampling ceiling is the expected divergence between $n$ random people ($n$ = valid model samples) and the remaining people, over 500 draws. Split-half reliability of item-level proportions, Spearman-Brown corrected[55], ranged from 0.70 to 1.00; no experiment fell below the planned 0.5.

Intervals for the bias tasks come from a two-level bootstrap[56] with 2,000 resamples: items are resampled with replacement and, within each item, the model’s choices are resampled (binomially, at the item’s observed rate), as are the people’s; rates and distances are recomputed on the resampled choices. Where every resample of a rate is identical, because the model chose the same option on every sample of every item, I give the Jeffreys interval over calls instead[57], marked in the text. Distances and correlations are biased under this resampling ($D_H$ cannot fall below zero, and sampling noise attenuates a correlation), so their intervals are centred on the estimate by subtracting the bootstrap bias, the mean of the resamples minus the estimate. For results pooled over models I also report a third level that resamples models, which with four or five models is coarse. Ratios are sums over model-item pairs. The mixed model (statsmodels MixedLM, REML) has crossed random intercepts for item and model and a fixed effect of setting, and a second version with a fixed effect of setting per model. The position $f = (D_H - C_H)/(A - C_H)$ uses the mean distance, mean ceiling and mean anchor over the same items. Entropy is in bits; the human reference is the mean entropy of ten draws from each item’s human proportions. Grammar, similarity, dose-response and the first-collection contrasts outside the bias tasks keep the item bootstrap of the plans, as marked.

Invalid answers (no parsable key) were at most 0.3% per condition in the first collection. In the second, invalid answers were at most 1.2% per condition (Qwen3-32B with thinking on, paraphrase 2), with one exception. DeepSeek-V3.2 with thinking off and the key alone produced 27 invalid answers in 920 calls (2.9%); 27 were cut by the 16-token cap, and 25 of those 27 were in the middle of writing out an expected-value sum. That exclusion is not random: it removes answers that were heading toward the calculation. Counting them as normative raises the rate from 56.8% to 58.4%; counting them as non-normative gives 55.4%. Either way it stays below the human rate on its items (63.9%).

# ETHICS

This study used only public, de-identified data (Psych-101 and the Jansen et al. materials) and commercial model APIs. No participants were recruited, and no ethics approval was sought.

## DATA ACCESSIBILITY

Psych-101 is public at https://huggingface.co/datasets/marcelbinz/Psych-101 (Apache-2.0). The Jansen et al. materials are public at https://osf.io/er9ms/. For every model call the deposit holds the last 600 characters of the visible response (not the full response), the parsed key, token counts and the returned model string; it also holds the rebuilt items with human counts, the twin lotteries, the fitted baseline, the four analysis plans with their hashes, all derived tables and all scripts (item reconstruction, prompts, twins, API collection, baseline fit, analysis, figures, tables and manuscript filling)[45]. Every number in this paper is read from the result files by script. Data and code are openly available on Zenodo at https://doi.org/10.5281/zenodo.24635898 (code MIT; derived data CC BY 4.0).

## DECLARATION OF AI USE (USE OF AI TOOLS)

An AI assistant (Claude, Anthropic) was used under the author’s direction to write the data-collection and analysis scripts and to support drafting and revision of the text. The author reviewed all material and takes full responsibility for the content. The five language models named in Methods were objects of study, not authors or tools of analysis.

## AUTHORS’ CONTRIBUTIONS

Paulo Câmara: conceptualization, methodology, software, formal analysis, investigation, data curation, visualization, writing (original draft), writing (review and editing).

## CONFLICT OF INTEREST DECLARATION

The author founded a company that develops AI systems; it paid for the model API calls used in this work and had no other role.

## FUNDING

No grant funding. The model API calls, about US$ 31 at list prices, were paid by a company the author founded (see Conflict of interest declaration).